\documentclass[letterpaper,10pt,conference]{ieeeconf}
\IEEEoverridecommandlockouts
\usepackage[T1]{fontenc}
\usepackage{amsmath,amssymb}
\usepackage{graphicx,booktabs,array}
\usepackage{cite}
\usepackage{microtype}
\usepackage[hidelinks,breaklinks=true]{hyperref}
\newcommand{\ind}{\mathbf{1}}
\newcommand{\Ntr}{N_{\mathrm{tr}}}
\newcommand{\nameid}[1]{\textsuperscript{#1}}

\hypersetup{pdftitle={Multimodal physiological workload measurement and cross-condition applicability during exoskeleton-assisted robot retrieval},
 pdfauthor={Chengwen Zhang, Dongyu Xie, Hongpeng Yu, Yan Xu, Cong Zhang, Song Tong, Haihang Wang, He Xu}}

\title{\LARGE\bfseries Multimodal physiological workload measurement and cross-condition applicability during exoskeleton-assisted robot retrieval}
\author{Chengwen~Zhang\nameid{a}, Dongyu~Xie\nameid{a}, Hongpeng~Yu\nameid{a,b,c,**}, Yan~Xu\nameid{f,****},\\[2pt]
Cong~Zhang\nameid{a}, Song~Tong\nameid{d,***}, Haihang~Wang\nameid{e}, and He~Xu\nameid{a,*}%
\thanks{\nameid{a}College of Mechanical and Electrical Engineering, Harbin Engineering University, 145 Nantong Street, Nangang District, Harbin 150001, China.}%
\thanks{\nameid{b}Shenyang Institute of Automation, Chinese Academy of Sciences, 135 Chuangxin Road, Hunnan District, Shenyang, Liaoning 110169, China.}%
\thanks{\nameid{c}State Quality \& Standards Laboratory of Robot, c/o Shenyang Institute of Automation, 135 Chuangxin Road, Hunnan District, Shenyang, Liaoning 110169, China.}%
\thanks{\nameid{d}Bay Area School of Applied Psychological Sciences, Beijing Normal University, 18 Jinfeng Road, Tangjiawan, Xiangzhou District, Zhuhai, Guangdong 519087, China.}%
\thanks{\nameid{e}Engineering Research Center of the Ministry of Education for Intelligent Rehabilitation Equipment and Detection Technologies, School of Mechanical Engineering, Hebei University of Technology, Tianjin 300401, China.}%
\thanks{\nameid{f}Engineering Training Center, Harbin Engineering University, 145 Nantong Street, Nangang District, Harbin 150001, China.}%
\thanks{\nameid{*}Primary corresponding author: He Xu (\href{mailto:xuhe@hrbeu.edu.cn}{xuhe@hrbeu.edu.cn}).}%
\thanks{\nameid{**}Co-corresponding author: Hongpeng Yu (\href{mailto:yuhongpeng@sia.cn}{yuhongpeng@sia.cn}).}%
\thanks{\nameid{***}Co-corresponding author: Song Tong (\href{mailto:s.tong@bnu.edu.cn}{s.tong@bnu.edu.cn}).}%
\thanks{\nameid{****}Co-corresponding author: Yan Xu (\href{mailto:xuyan99@hrbeu.edu.cn}{xuyan99@hrbeu.edu.cn}).}%
\thanks{Haihang Wang: \href{mailto:wanghaihang@hebut.edu.cn}{wanghaihang@hebut.edu.cn}.}%
}

\begin{document}
\maketitle
\thispagestyle{plain}
\pagestyle{plain}

\begin{abstract}
When industrial exoskeletons are introduced into manual retrieval of magnetic wall-climbing robots on ship hulls, it remains unclear whether physiological workload models calibrated on unassisted handling can be applied without recalibration. In a $2\times2$ Latin square crossover study, 44 healthy men retrieved an 8.2 kg robot without exoskeletons (WO) and with combined upper- and lower-limb exoskeletons (WE), using weighted NASA-TLX scores as subjective reference. Paired quality control retained 29 participants (58 sessions, 174 trials). To evade handling motion artifacts, pre-action 10 s frontal EEG $\alpha$/$\beta$ power and ECG heart rate were combined with full-session respiratory rate mean and standard deviation in a respiration-guided dual-kernel residual correction (R-DKRC) model. Under leave-one-subject-out validation trained exclusively on WO data with frozen parameters and median splits, R-DKRC correctly classified 27/29 participants per condition (93.10\% accuracy) and 26/29 in both conditions (89.66\%), achieving balanced accuracy (BA) of 93.33\% (WO) and 90.00\% (WE; difference 95\% CI: $-$16.07 to +7.95 percentage points) and AUC of 0.9667 and 0.9079, detecting all 19 high-workload WE cases. In WE testing, R-DKRC missed two fewer high-workload cases with one extra false positive than respiration alone (+0.26 percentage points BA, McNemar $p=1.00$) and yielded identical binary classifications to fixed-weight fusion. Paired condition differences were non-significant after Holm correction. Wireless near-eye physiological display was also demonstrated using Rokid RV101 smart glasses, informing recalibration-free reuse and sensor trade-offs.
\end{abstract}


\section{Introduction}\label{sec:1}

In shipbuilding, inspection, and hull maintenance, magnetic wall-climbing robots are increasingly deployed to replace human operators in elevated surface tasks.
For example, the Sparrow robot developed by Enjikalayil Abdulkader et al. autonomously traverses steel hull plates to perform thickness measurements~\cite{ref01}.
However, automating surface operations does not eliminate manual intervention across the full workflow.
While large-scale hull-cleaning systems such as HullSkater incorporate dedicated launch and recovery ramps~\cite{ref02}, the capital and maintenance costs of specialized handling rigs are difficult to justify for intermittent weld inspection, localized gauging, and ad-hoc repair, where hull curvature, scaffolding, and piping further restrict mechanical deployment space.
Consequently, compact magnetic robots---such as Scorpion 2 (10.5 kg), whose user manual explicitly prescribes manual detachment and carrying procedures~\cite{ref03}---still require manual retrieval and transfer.
During retrieval, operators must first overcome strong magnetic adhesion to detach the unit, immediately support its dead weight while turning and lowering it smoothly to the ground, and continuously monitor robot posture and surrounding hazards, constituting a compound task that combines high physical exertion with sustained cognitive control.

To mitigate musculoskeletal strain during repetitive manual handling, industrial exoskeletons are increasingly adopted in construction and manufacturing environments.
Systematic reviews and field evaluations indicate that both passive and powered exoskeletons can redistribute joint loads and reduce localized muscle fatigue or physical exertion~\cite{ref04,ref05,ref06}.
Nevertheless, assistive effects are neither uniform nor guaranteed.
Repetitive lifting trials with passive lumbar exoskeletons have revealed pronounced inter-subject variability in metabolic and cardiorespiratory responses~\cite{ref07}, and load-reduction benefits observed under standardized lifting do not consistently transfer to actual warehouse order picking, underscoring strong task dependence~\cite{ref08}.
Moreover, mechanical constraints and actuator dynamics can impose additional motor-coordination and attentional demands: studies in construction framing and material handling report that both passive and active exoskeletons may alter workers' cognitive load~\cite{ref09,ref10,ref11,ref12}, with effects on motor and attentional performance extending beyond group-mean summaries~\cite{ref13}.
Introducing an exoskeleton can therefore perturb both physiological states and their correspondence with perceived workload.

Accurately evaluating compound workload during exoskeleton-assisted handling requires careful selection and interpretation of subjective and objective metrics.
The weighted NASA Task Load Index (NASA-TLX) characterizes perceived workload across six subscales: mental demand, physical demand, temporal demand, performance, effort, and frustration~\cite{ref14}.
Prior work emphasizes that relying solely on the global composite score can mask opposing shifts across dimensions, necessitating separate examination of physical demand and other subscales~\cite{ref15}.
Furthermore, when subjective ratings, physiological signals, and behavioral indicators are collected concurrently, individual measures often exhibit divergent sensitivity and directionality~\cite{ref16}.
Objective physiological sensing---including electroencephalography (EEG), cardiovascular indices, and respiration---is therefore widely used to complement questionnaires, as reviews and meta-analyses demonstrate that EEG spectral power tracks cognitive demand while cardiorespiratory metrics reflect combined metabolic expenditure and task stress~\cite{ref17,ref18,ref19}.

Translating multimodal physiological monitoring to dynamic industrial handling, however, poses dual challenges in signal quality and multi-source synchronization.
Physical exertion and cognitive demand simultaneously modulate physiological responses~\cite{ref20}, and loaded body movement introduces severe electromyographic and electrode-motion artifacts into EEG recordings whose magnitude varies across individuals and movement conditions~\cite{ref21,ref22}.
Even with adaptive filtering, the reliability of EEG-based workload estimation in ambulant users remains constrained by movement intensity~\cite{ref23}.
In addition, wearable multimodal rigs lacking a shared hardware trigger suffer from inter-device clock offsets and transmission latencies that degrade event-window alignment~\cite{ref24}.
Although multimodal fusion has outperformed single-modality baselines in driving and passenger-ship navigation~\cite{ref25,ref26,ref27}, targeted experimental evidence remains scarce for short, high-dynamic robot retrieval tasks regarding how to balance signal integrity against temporal coverage under heavy motion artifacts and how much each modality genuinely contributes.

Beyond single-condition accuracy, engineering utility hinges on cross-condition applicability when assistive equipment changes.
Previous studies have examined the robustness of multimodal task-load models across task transitions~\cite{ref28}, the impact of inter-subject EEG distribution shifts on generalization~\cite{ref29}, and semi-supervised domain adaptation using limited target labels for cross-task EEG classification~\cite{ref30}.
For wearable assistive devices specifically, Hochreiter et al. demonstrated that exoskeleton-induced domain shifts substantially degrade human activity recognition models trained on unassisted data~\cite{ref31}.
In industrial workstations where physiological monitoring for conventional handling is already established, exoskeletons are typically introduced into existing workflows; if workload models are overly sensitive to exoskeleton wear, costly target-domain data collection and recalibration become mandatory.
Yet, for manual retrieval of hull-climbing robots, direct evidence is lacking on whether a model trained exclusively on unassisted handling can classify unseen participants' relative workload under exoskeleton assistance without recalibration, and what accuracy gains or false-alarm trade-offs multimodal fusion incurs relative to simpler baselines.

\begin{figure}[!t]
  \centering
  \includegraphics[width=\linewidth,height=.55\textheight,keepaspectratio]{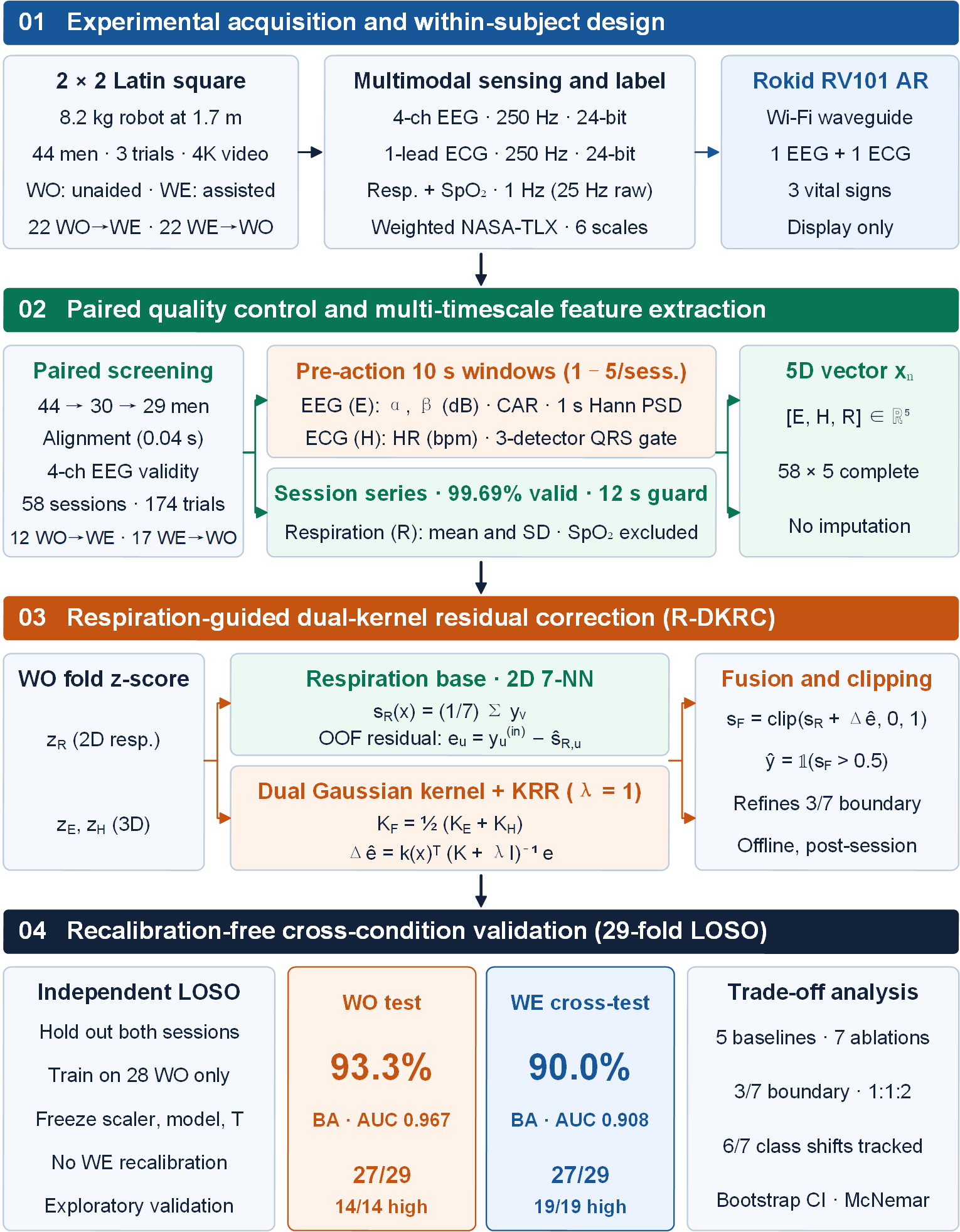}
  \caption{Study design and workload measurement. Participants retrieved the robot without (WO) and with (WE) exoskeletons. The respiration-guided dual-kernel residual correction model (R-DKRC) was trained on WO sessions only. BA, balanced accuracy. AUC, area under the receiver operating characteristic curve. LOSO, leave-one-subject-out validation.}
  \label{fig:1}
\end{figure}

To address these gaps, we conducted a within-subject crossover study of manual magnetic wall-climbing robot retrieval, designating unassisted handling (WO) as the calibration condition and combined upper- and lower-limb exoskeleton assistance (WE) as the recalibration-free cross-condition test.
Three questions were investigated: (1) under dynamic handling artifacts, whether a five-dimensional feature set combining pre-action jointly valid windows (EEG and heart rate) with session-level respiration statistics can distinguish relative workload in WO sessions, and how individual modalities contribute; (2) with all model parameters, scaling rules, and subjective splits frozen from WO training, whether a respiration-guided dual-kernel residual correction (R-DKRC) model maintains classification capability in unseen WE sessions without recalibration, and how its gains and costs compare with single-modality and simple fusion baselines; and (3) whether a wireless near-eye display link can be implemented for on-site observers to visualize multichannel physiological waveforms and vital signs.
Fig.~\ref{fig:1} outlines the overall research framework; Section~\ref{sec:2} details the experimental protocol, quality control, and modeling; Section~\ref{sec:3} presents validation and demonstration results; Section~\ref{sec:4} discusses mechanisms, practical implications, and limitations; and Section~\ref{sec:5} concludes the paper.

\section{Materials and Methods}\label{sec:2}

\subsection{Experimental design and data acquisition}\label{sec:2.1}

\begin{figure*}[p]
  \centering
  \includegraphics[width=\linewidth,height=.888\textheight,keepaspectratio]{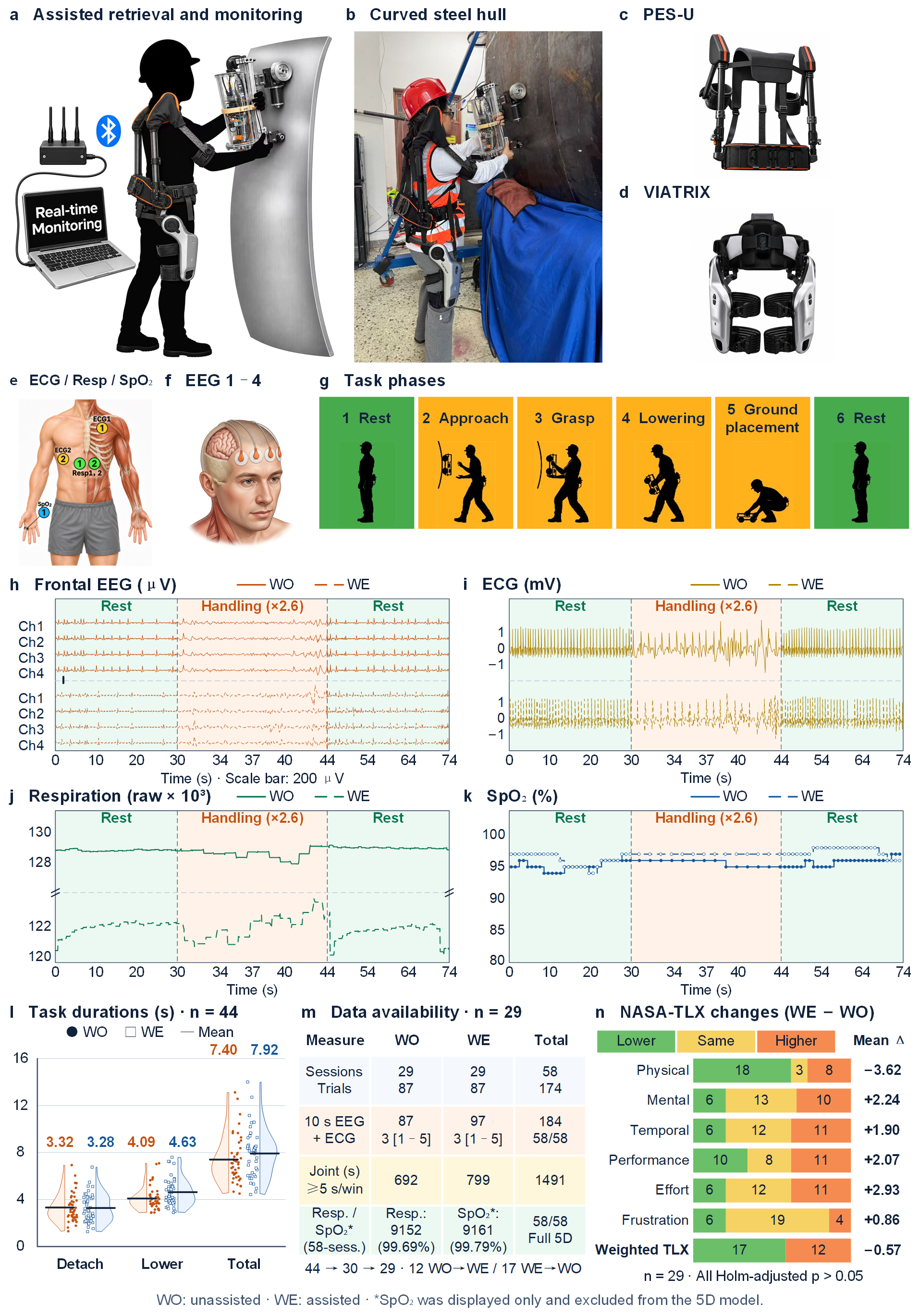}
  \caption{Robot retrieval and physiological measurements. Panels a--g show the apparatus, sensors and task phases. Panels h--k show frontal electroencephalography (EEG), electrocardiography (ECG), respiration and oxygen saturation ($\mathrm{SpO}_2$). Phase durations (l) cover all 44 participants. Data availability (m) and changes in NASA Task Load Index scores (n) cover the 29 retained pairs. WO and WE denote unassisted and assisted retrieval.}
  \label{fig:2}
\end{figure*}

A within-subject crossover experiment was conducted with 44 healthy male participants aged 20--30 years.
Each participant completed one retrieval session without exoskeletons (WO) and one session wearing a combined exoskeleton system (WE).
The magnetic wall-climbing robot weighed 8.2 kg and was initially attached to a curved steel mock-up ship hull approximately 1.7 m above the floor, with identical task requirements across conditions (Fig.~\ref{fig:2}a, b).
In the WE condition, participants concurrently wore a passive upper-limb support exoskeleton (PES-U, providing mechanical arm elevation support) and a powered lower-limb exoskeleton (VIATRIX, operating in AI-adaptive assistance mode; main unit mass 3.0 kg excluding battery; nominal combined assistance torque 46 $\mathrm{N}\!\cdot\!\mathrm{m}$; Fig.~\ref{fig:2}c, d).
Nominal device torque specifications do not represent directly measured human joint unloading, and the individual contributions of the two exoskeletons were not separated.

Before formal recording in each condition, participants performed two practice lifts to familiarize themselves with the retrieval procedure, plus an additional 2--3 min adaptation period after donning the exoskeletons; a 5--10 min rest interval separated the two sessions.
No fixed movement pace was imposed, allowing participants to self-pace the task naturally.
Each session comprised three consecutive retrieval trials following the sequence of rest, approach, grasp, detachment and lowering, ground placement, and return to rest (Fig.~\ref{fig:2}g).
All sessions were recorded by a primary 4K video camera at 60 frames/s to annotate three key event timestamps: initial robot contact, detachment from the steel plate, and ground placement.

In within-subject repeated-measures designs, condition order can introduce practice or fatigue period effects.
To balance condition and experimental period at the cohort level, a $2\times2$ Latin square design was used to assign the 44 participants.
Denoting WO as condition $c=0$ and WE as $c=1$, and letting $g\in\{1,2\}$ index the sequence group and $p\in\{1,2\}$ index the experimental period, the design matrix $L=[L_{g,p}]_{2\times2}$ maps each pair $(g,p)$ to its assigned condition via modular arithmetic:

\begin{equation}\label{eq:1}
L_{gp}=(g+p-2)\bmod 2,\qquad L=\begin{bmatrix}0&1\\1&0\end{bmatrix}
\end{equation}

In Eq.~\eqref{eq:1}, mod denotes the modulo operation, with rows $g=1$ and $g=2$ corresponding to the $\mathrm{WO}\!\to\!\mathrm{WE}$ and $\mathrm{WE}\!\to\!\mathrm{WO}$ sequence groups, respectively.
Defining the indicator function $\ind(\cdot)$ as 1 when its argument is true and 0 otherwise, every condition $c\in\{0,1\}$ satisfies dual row- and column-wise orthogonal balance:

\begin{equation}\label{eq:2}
\begin{aligned}
\sum_{p=1}^{2}\ind(L_{gp}=c)&=1,\qquad
\sum_{g=1}^{2}\ind(L_{gp}=c)=1,\\[-1pt]
&\hspace{30pt} c\in\{0,1\}.
\end{aligned}
\end{equation}

Eq.~\eqref{eq:2} ensures that each sequence group $g$ completes both conditions once across the two periods and each period $p$ covers both conditions.
Assigning the 44 participants equally to the two groups ($n_1=n_2=22$), the resulting count $N_{p,c}$ of participants receiving condition $c$ in period $p$ is given by Eq.~\eqref{eq:3}:

\begin{equation}\label{eq:3}
N_{p,c}=\sum_{g=1}^{2}n_g\,\ind(L_{gp}=c)=22,\quad p\in\{1,2\}
\end{equation}

\begin{figure*}[p]
  \centering
  \includegraphics[width=\linewidth,height=.912\textheight,keepaspectratio]{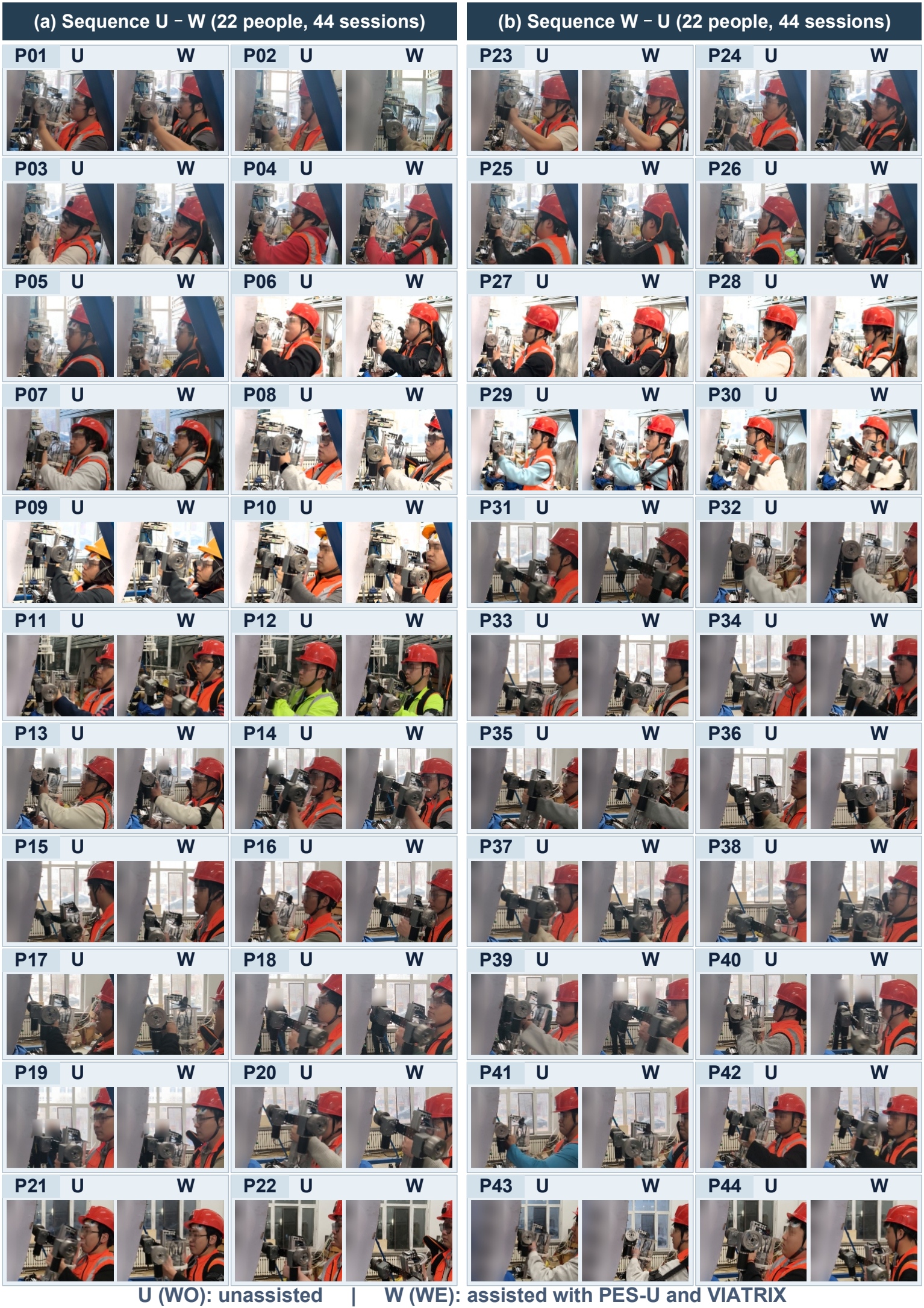}
  \caption{Paired views of all 88 sessions. Each row of pairs shows participants in the unassisted-first (a) and assisted-first (b) sequences. For each participant, the unassisted image (U, WO) appears on the left and the assisted image (W, WE) on the right, regardless of session order.}
  \label{fig:3}
\end{figure*}

Thus, exactly 22 of the initial 44 participants performed $\mathrm{WO}\!\to\!\mathrm{WE}$ and 22 performed $\mathrm{WE}\!\to\!\mathrm{WO}$, yielding $N_{p,c}=22$ for both conditions in each period (Fig.~\ref{fig:3} presents the paired retrieval overview of all 44 participants; post-QC sequence counts are reported in Section~\ref{sec:3.1}).
Notably, a Latin square balances period-position effects but cannot completely eliminate potential carryover effects from the first session to the second.

Four physiological modalities were recorded concurrently: four-channel frontal EEG (referenced behind the right ear), single-lead chest ECG, dual-electrode thoracic respiration, and a finger-ring pulse oximeter for $\mathrm{SpO}_2$ (Fig.~\ref{fig:2}e, f).
Wireless sensor modules transmitted data via a WS-016 wireless receiver over USB to a host PC, retaining independent timestamps for each modality (Table~\ref{tab:1}).

\begin{table*}[!t]
\centering
\caption{Physiological signal acquisition devices and specifications}
\label{tab:1}
\small
\renewcommand{\arraystretch}{1.13}
\setlength{\tabcolsep}{3pt}
\begin{tabular*}{\linewidth}{@{\extracolsep{\fill}}llll@{}}
\toprule
\textbf{Device} & \textbf{Model} & \textbf{Acquired signal} & \textbf{Key specifications} \\
\midrule
Wireless receiver & WS-016 & Multimodal aggregation & Wireless reception, USB transfer \\
EEG module & WS-001 & 4-channel frontal EEG & 250 Hz, 24-bit, gain 24$\times$ \\
ECG module & WS-002 & Single-lead ECG & 250 Hz, 24-bit, gain 12$\times$ \\
Respiration module & WS-002 & Respiration (RESP) & Dual-electrode, 25 Hz raw protocol, 1 Hz rate output \\
Pulse oximeter ring & SW-004 & Blood oxygen saturation ($\mathrm{SpO}_2$) & 1 Hz recording \\
\bottomrule
\end{tabular*}
\end{table*}

Following head-worn vital-sign monitoring concepts~\cite{ref32}, a wireless near-eye display link was implemented for on-site observers.
A custom-built host PC acquisition application read real-time updates of one frontal EEG waveform, one ECG waveform, and numeric heart rate, respiratory rate, and $\mathrm{SpO}_2$ values and forwarded them over Wi-Fi to Rokid RV101 smart glasses worn by the observer.
After formatting numeric values and rendering the two waveforms, the glasses optically superimposed the virtual display onto the live scene via a Micro-LED light engine and diffractive waveguide (total internal reflection from in-coupling to out-coupling gratings), allowing observers to view operator physiology while directly watching robot retrieval.
This link was used solely for live visualization and did not participate in offline feature extraction or model inference.

Immediately after completing all three retrieval trials in session $n$, the experimenter explicitly instructed each participant to evaluate their overall experience across all three trials using the weighted NASA-TLX questionnaire~\cite{ref14}.
Six subscales (indexed by $q\in\{1,\ldots,6\}$: mental demand, physical demand, temporal demand, performance where 0 = good and 100 = poor, effort, and frustration) were assigned raw ratings $S_{n,q}\in[0,100]$.
Fifteen pairwise comparisons yielded integer subscale weights $w_{n,q}\in\{0,\ldots,5\}$ summing to 15, from which the session weighted total score $W_n\in[0,100]$ was computed via Eq.~\eqref{eq:4}:

\begin{equation}\label{eq:4}
W_n=\frac{1}{15}\sum_{q=1}^{6} w_{n,q}S_{n,q},\qquad \sum_{q=1}^{6}w_{n,q}=15
\end{equation}

The weighted score $W_n$ served as the subjective workload reference rather than the unweighted six-subscale average.
Fig.~\ref{fig:2} summarizes the experimental setup, sensor layout, representative single-session signals, and summary statistics.

\subsection{Signal quality control and feature extraction}\label{sec:2.2}

Before processing, paired integrity across physiological recordings, action videos, and NASA-TLX questionnaires was verified for each participant, and all weighted NASA-TLX scores were independently re-checked.
Participant screening was strictly paired: both WO and WE sessions of a participant had to pass temporal alignment, recording completeness, and four-channel EEG joint-validity criteria; failure in either session resulted in paired exclusion, without selection based on workload scores or model outputs.
All subsequent statistical tests and model evaluations treated each participant as the independent statistical unit, without duplicating trials or time windows as independent samples.

Because the acquisition system lacked a shared hardware trigger, video events and physiological streams were aligned via within-session event-consistency matching.
Taking the first EEG sample of each session as $t=0$, a single fixed time offset per session was searched within $\pm$8 s at 0.04 s resolution using acquisition timestamps, video annotations, and physiological waveform disturbances so that all three trials shared one constant offset (no per-trial shifting or sample deletion).
Sessions not passing the primary consistency check underwent secondary verification combining four-channel EEG baseline shifts and high-frequency ECG disturbance envelopes; waveform disturbances were used exclusively for alignment and never as model inputs.
Without a hardware trigger, internal repeatability was quantified by leave-one-trial-out offset checks rather than claiming absolute synchronization accuracy.

\begin{figure*}[!t]
  \centering
  \includegraphics[width=\linewidth,height=.555\textheight,keepaspectratio]{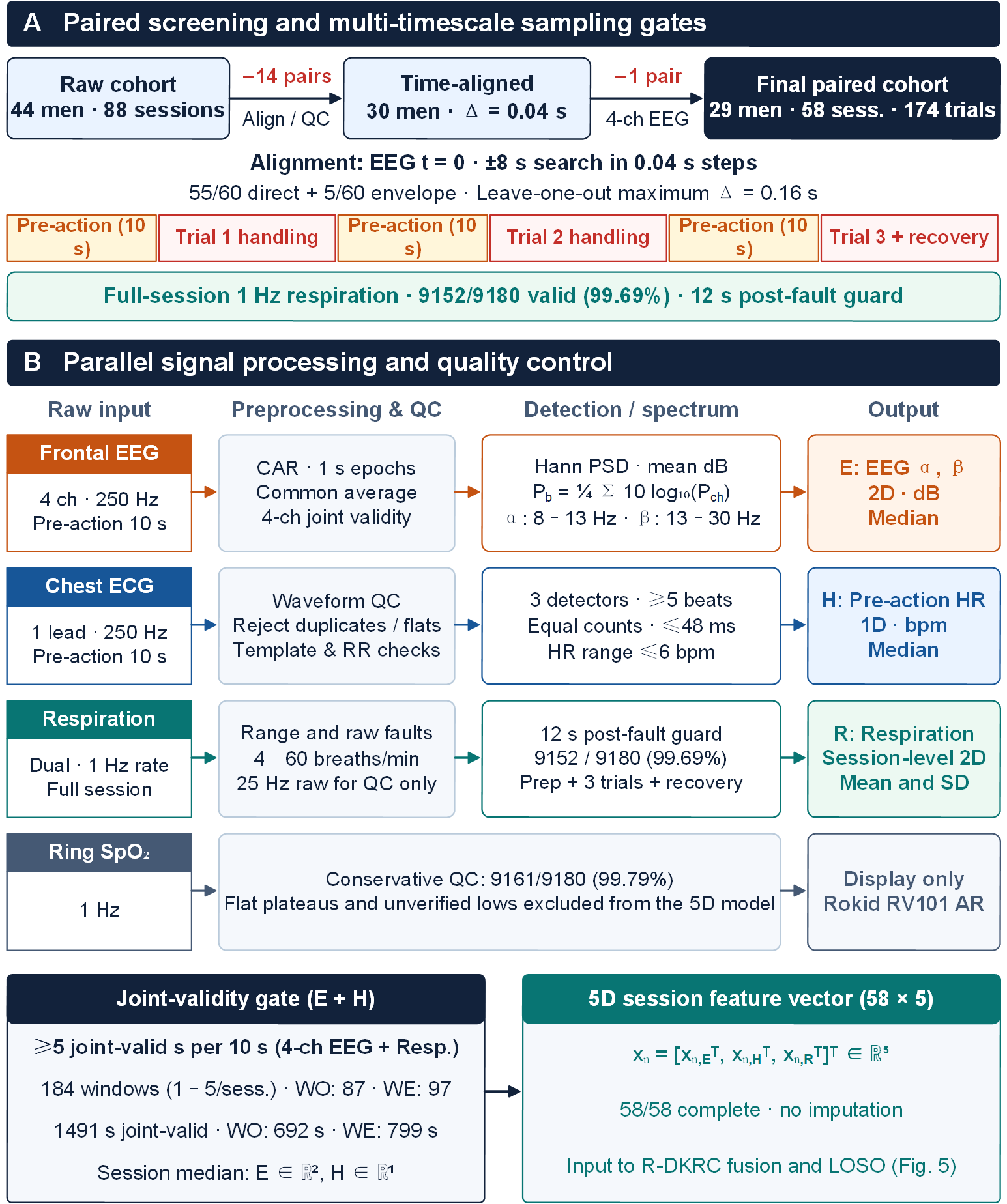}
  \caption{Paired screening (A) and signal processing (B). Three ECG detectors had to agree on the count of at least five beats per 10 s window. EEG and respiratory rate had to be jointly valid for at least 5 s. CAR, common average reference. PSD, power spectral density. HR, heart rate. SD, standard deviation. QC, quality control. $\mathrm{SpO}_2$ was used for display only.}
  \label{fig:4}
\end{figure*}

Vigorous body motion during robot detachment and loaded lowering induced pronounced artifacts in EEG and ECG (Fig.~\ref{fig:2}h, i)~\cite{ref21}.
To balance signal reliability against temporal coverage, a multi-timescale feature extraction strategy was adopted (Fig.~\ref{fig:4}): EEG and heart rate were extracted from qualified 10 s pre-action windows preceding robot contact (with window midpoints typically spanning approximately 6--30 s prior to contact and yielding 1--5 qualified windows per session depending on pre-trial rest duration and signal quality), whereas respiration features were computed over the entire valid session.
Modality-specific quality control and feature calculations were as follows:

First, pre-action frontal EEG $\alpha$ and $\beta$ band powers (denoted E; 2D, in dB).
Four-channel EEG signals underwent common average referencing and were segmented into non-overlapping 1 s (250-sample) epochs, retaining only epochs where all four channels were simultaneously valid.
Each channel was demeaned, multiplied by a symmetric Hann window~\cite{ref33}, and transformed to single-sided power spectral density to integrate $\alpha$ ($8\le f<13~\mathrm{Hz}$) and $\beta$ ($13\le f<30~\mathrm{Hz}$) band power; values were converted to decibels per channel before averaging across the four channels, rather than averaging raw waveforms first.

Second, pre-action heart rate (denoted H; 1D, in bpm).
After screening single-lead ECG for continuity, duplicated segments, and flatline anomalies, beats were detected in parallel using three QRS detectors based on multi-algorithm agreement criteria~\cite{ref34}: 10--35 Hz local peak-to-peak amplitude, 12--32 Hz band energy, and 9--35 Hz squared gradient, together with waveform-template and beat-interval stability checks.
A qualified 10 s window required at least five beats, exact beat-count agreement across all three detectors, beat-to-beat timing discrepancy $\leq$ 48 ms, and inter-detector heart-rate range $\leq$ 6 bpm.
Each detector converted mean inter-beat interval to heart rate, and the three-detector median was taken (short-window HR usability does not imply heart-rate variability applicability).

Third, session-level respiratory rate mean and sample standard deviation (denoted R; 2D, in breaths/min).
Although the module specifies a 25 Hz raw protocol rate, repeated raw code writes occurred; thus raw codes were used solely to flag out-of-range, missing, or stuck faults rather than reconstructing respiratory waveforms, while modeling used the 1 Hz device-output respiratory rate.
Readings outside 4--60 breaths/min and fault segments---extended by a 12 s post-fault guard band---were excluded, and the mean and sample standard deviation were calculated over all valid session readings covering preparation, handling, and recovery~\cite{ref19,ref35}. $\mathrm{SpO}_2$ records exhibited persistent flat plateaus and unverified low readings in some sessions and were therefore restricted to auxiliary display rather than modeling.

Finally, every qualified pre-action 10 s ECG window was required to contain at least 5 s of simultaneously valid four-channel EEG and respiratory rate.
Taking the session median of $\alpha$ power, $\beta$ power, and heart rate across qualified windows yields the modality sub-vectors $x_{n,E}\in\mathbb{R}^2$ (EEG) and $x_{n,H}\in\mathbb{R}^1$ (HR), which are concatenated with the session respiration sub-vector $x_{n,R}\in\mathbb{R}^2$ (mean and sample SD) to output a unique five-dimensional feature vector $x_n=[x_{n,E}^{\mathsf T},x_{n,H}^{\mathsf T},x_{n,R}^{\mathsf T}]^{\mathsf T}\in\mathbb{R}^5$ for each session $n$.

\subsection{Multimodal fusion model}\label{sec:2.3}

\begin{figure*}[p]
  \centering
  \includegraphics[width=\linewidth,height=.545\textheight,keepaspectratio]{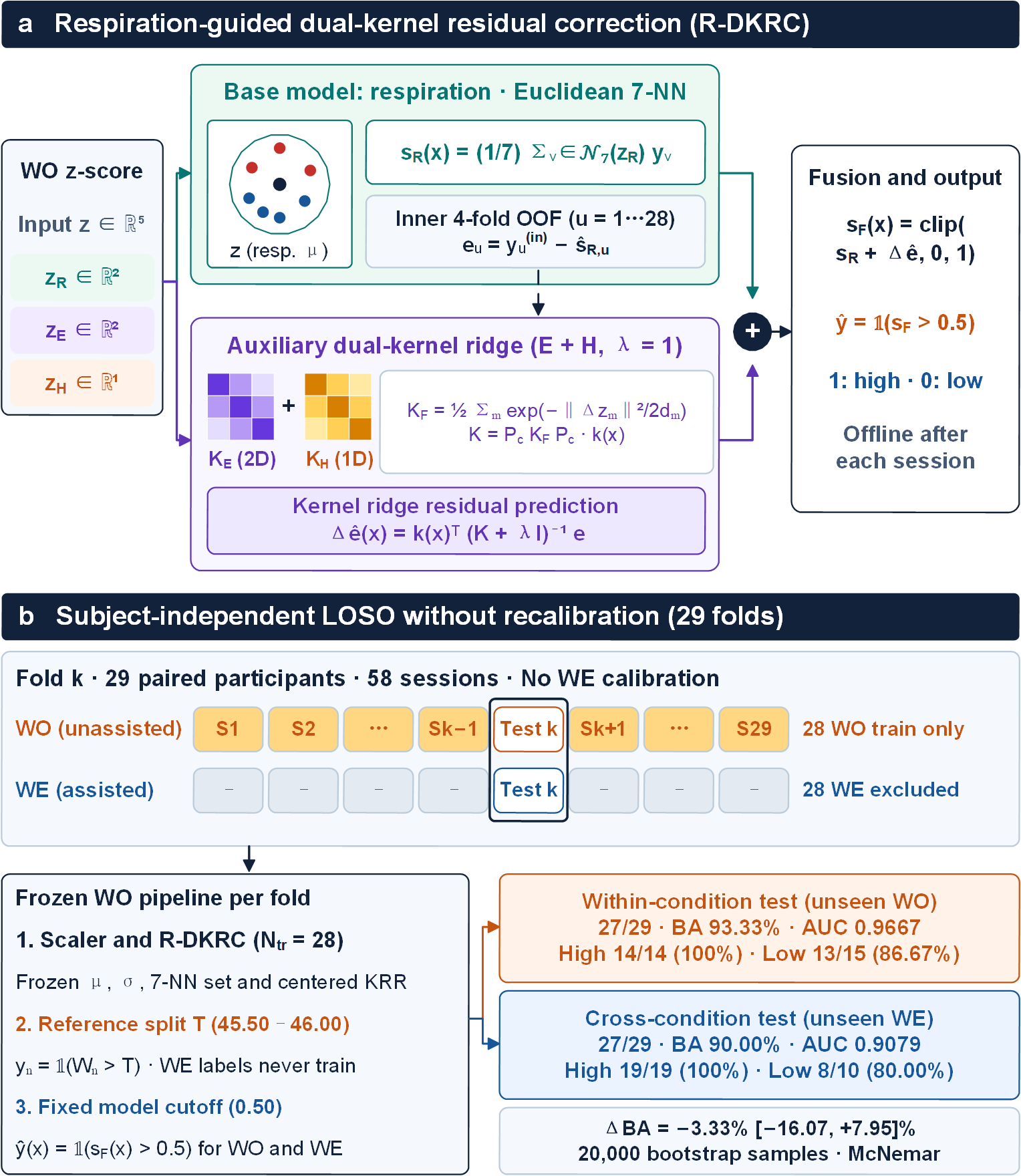}
  \caption{Respiration-guided dual-kernel residual correction (a) and leave-one-subject-out validation (b). The seven-nearest-neighbor model used respiration (R). EEG (E) and heart rate (H) provided a residual correction. OOF, out-of-fold. KRR, kernel ridge regression. Each fold used 28 unassisted sessions (WO) for training and both sessions of the held-out participant for testing, without recalibration for assistance (WE).}
  \label{fig:5}
\end{figure*}

Leveraging multimodal complementarity~\cite{ref36} and the dominant discriminative strength of respiration observed in unassisted screening, we developed the respiration-guided dual-kernel residual correction (R-DKRC) model (Fig.~\ref{fig:5}).
In each LOSO fold, the model takes as input the outer WO training set $\{(x_u,W_u)\}_{u=1}^{\Ntr}$ ($\Ntr=28$ participants) and a held-out test vector $x\in\mathbb{R}^5$.
First, the training subjective median split $T=\operatorname{median}(\{W_u\}_{u=1}^{\Ntr})$ defines binary training labels $y_u=\ind(W_u>T)\in\{0,1\}$.
Second, each feature dimension is z-score standardized using only the outer training mean and standard deviation, mapping every $x_u$ to $z_u=[z_{E,u}^{\mathsf T},z_{H,u}^{\mathsf T},z_{R,u}^{\mathsf T}]^{\mathsf T}\in\mathbb{R}^5$ ($z_{E,u}\in\mathbb{R}^2$, $z_{H,u}\in\mathbb{R}^1$, $z_{R,u}\in\mathbb{R}^2$) and test vector $x$ to $z=[z_E^{\mathsf T},z_H^{\mathsf T},z_R^{\mathsf T}]^{\mathsf T}$.

In the standardized 2D respiration space, the index set $\mathcal{N}_7(z_R)\subset\{1,\ldots,\Ntr\}$ of the 7 nearest training neighbors to $z_R$ is retrieved by Euclidean distance~\cite{ref37}, yielding the respiration base score $s_R(x)\in[0,1]$.
To avoid in-sample overfitting when estimating training residuals, inner 4-fold cross-fitting~\cite{ref38} is executed inside the outer training set---independently re-estimating the inner median split $T_{\mathrm{in}}$, inner binary label $y_u^{(\mathrm{in})}=\ind(W_u>T_{\mathrm{in}})$, and standardization per inner fold---to produce each training sample's out-of-fold base prediction $\widehat{s}_{R,u}$ and residual $e_u$ (collected into $e=[e_1,\ldots,e_{\Ntr}]^{\mathsf T}\in\mathbb{R}^{\Ntr}$):

\begin{equation}\label{eq:5}
\begin{aligned}
s_R(x)&=\frac{1}{7}\sum_{v\in\mathcal{N}_7(z_R)} y_v,\\
e_u&=y_u^{(\mathrm{in})}-\widehat{s}_{R,u}
\end{aligned}
\end{equation}

Here, inner 4-fold cross-fitting served solely for unbiased residual estimation rather than independent nested model selection.
For any two standardized vectors $z_a$ and $z_b$, modality-specific Gaussian kernels with dimension scales $d_E=2$ (EEG) and $d_H=1$ (HR) are combined with equal weights into the dual-kernel similarity $K_F(z_a,z_b)$~\cite{ref39,ref40}:

\begin{equation}\label{eq:6}
K_F(z_a,z_b)=\frac{1}{2}\!\sum_{m\in\{E,H\}}\!\exp\!\left(-\frac{\lVert z_{m,a}-z_{m,b}\rVert^2}{2d_m}\right)
\end{equation}

Evaluating Eq.~\eqref{eq:6} over all training pairs forms $K_F\in\mathbb{R}^{\Ntr\times\Ntr}$, and between $z$ and training vectors forms $k_F(x)\in\mathbb{R}^{\Ntr}$.
With centering projector $P_c=I-(1/\Ntr)\,\mathbf{1}\mathbf{1}^{\mathsf T}$ (identity matrix $I$, all-ones vector $\mathbf{1}$), the centered training kernel matrix $K=P_c K_F P_c$ and centered test vector $k(x)=P_c[k_F(x)-(1/\Ntr)K_F\mathbf{1}]$ fit $e$ via kernel ridge regression ($\lambda=1$) to output the clipped corrected score $s_F(x)\in[0,1]$:

\begin{equation}\label{eq:7}
s_F(x)=\operatorname{clip}\!\left[s_R(x)+k(x)^{\mathsf T}(K+\lambda I)^{-1}e,\,0,\,1\right]
\end{equation}

Finally, Eq.~\eqref{eq:7} outputs the binary predicted workload class $\widehat{y}(x)=\ind(s_F(x)>0.5)\in\{0,1\}$, assigning relatively high workload when $s_F(x)>0.5$ and relatively low workload otherwise ($s_F(x)$ is uncalibrated and not a posterior probability).
Because $x_{n,R}$ aggregates full-session respiration statistics, R-DKRC operates as an offline post-session classifier.

\subsection{Validation protocol and statistical analysis}\label{sec:2.4}

In the WO condition, five regularized standard classifiers were benchmarked on the directly concatenated 5D features: class-balanced logistic regression (LR), radial-basis support vector machine (SVM)~\cite{ref41}, random forest (RF)~\cite{ref42}, XGBoost~\cite{ref43}, and 7-nearest neighbors (KNN; Euclidean distance, uniform voting), using decision function $>$ 0 for LR and SVM and score $>$ 0.5 for the remaining models.
Seven modality ablations were conducted within the fixed residual framework (replacing the base score with training high-workload prevalence when respiration was excluded), alongside four fusion comparators: 5D concatenation + KNN, 1:1:2 fixed-weight fusion of modality-specific 7-NN scores, L2 logistic-regression stacking on inner 4-fold out-of-fold scores, and coverage-adaptive weighting (scaling 1:1:2 weights by valid coverage relative to training medians, capped at 1).

Cross-condition applicability was evaluated by leave-one-subject-out (LOSO) cross-validation~\cite{ref44}.
In each fold, both WO and WE sessions of one participant were held out; standardization parameters, model parameters, and the weighted NASA-TLX median split $T$ were determined exclusively from the remaining $\Ntr=28$ participants' WO sessions and then frozen to test both held-out sessions.
Two thresholds were strictly distinguished: the subjective split $T$ defined the reference label $y_n=\ind(W_n>T)$ (WE questionnaires served only to establish reference labels and never entered calibration), whereas the model threshold 0.5 yielded the predicted class $\widehat{y}(x)=\ind(s_F(x)>0.5)$.
Because preprocessing finalization, candidate screening, and evaluation occurred within the same cohort---and questionnaires were re-checked after inspecting early outputs---these results represent exploratory internal validation.

With relatively high workload as the positive class, balanced accuracy $\mathrm{BA}=(\mathrm{SEN}+\mathrm{SPE})/2$~\cite{ref45} was the primary metric, supplemented by accuracy (ACC), sensitivity (SEN), specificity (SPE), and ROC-AUC~\cite{ref46}.
Paired differences (WE minus WO) across the 5 physiological features and 7 subjective metrics were evaluated with two-sided paired t-tests, reporting mean differences, 95\% CIs, standardized effect sizes $d_z$, and Holm-adjusted p-values across all 12 comparisons~\cite{ref47}; the 35 Spearman correlations between physiological and subjective changes were likewise Holm-adjusted.
For fixed out-of-fold predictions, 20,000 paired participant-level bootstrap resamples estimated 95\% CIs~\cite{ref48} (stratified paired bootstrap for the WO comparison against respiration-only), and per-participant classification discordance was tested using two-sided exact McNemar tests~\cite{ref49} at a significance level of 0.05.

\section{Results}\label{sec:3}

\subsection{Data quality and paired comparisons}\label{sec:3.1}

The initial 44 participants completed 88 sessions and 264 robot retrieval trials.
Paired screening for video--physiology temporal alignment and recording completeness excluded 14 participants (retaining 30 participants, 60 sessions); one additional participant was excluded in pair for failing four-channel frontal EEG joint validity, yielding a final cohort of 29 participants (65.91\%), 58 sessions, and 174 retrieval trials (12 $\mathrm{WO}\!\to\!\mathrm{WE}$, 17 $\mathrm{WE}\!\to\!\mathrm{WO}$).
Among the 60 aligned sessions, 55 passed primary consistency checks directly and 5 passed secondary dual verification via EEG baseline shifts and high-frequency ECG envelopes; leave-one-trial-out verification showed a median maximum offset discrepancy of 0.04 s (maximum 0.16 s).

Across both conditions, 184 qualified pre-action 10 s ECG windows were retained (87 WO, 97 WE; median 3 windows per session, range 1--5), providing 1491 s of simultaneously valid four-channel EEG and respiratory rate (692 s WO, 799 s WE).
Quality control retained 9152/9180 session respiratory-rate records (99.69\%), while conservative screening retained 9161/9180 $\mathrm{SpO}_2$ records (99.79\%), which remained display-only due to persistent flat plateaus and unverified low values.
Complete five-dimensional feature vectors were obtained for all 58 sessions without imputation.

Wearing the exoskeletons reduced mean physical demand by 3.62 points (18 decreased, 3 unchanged, 8 increased) while increasing mean mental demand by 2.24 points and effort by 2.93 points (Table~\ref{tab:2}).
Mean weighted NASA-TLX changed from 42.74 to 42.16 (paired mean difference $-$0.57, 95\% CI: $-$3.86 to 2.71, $d_z$ = $-$0.07; 17 decreased, 12 increased; individual range $-$19.67 to +15.00).
None of the 12 paired physiological and subjective comparisons or the 35 physiological--subjective change Spearman correlations reached statistical significance after Holm correction; moreover, the upward tendency in pre-action EEG $\alpha$ power did not persist when computed over the full session.

\begin{table*}[p]
\centering
\caption{Paired differences in physiological features and subjective workload}
\label{tab:2}
\small
\renewcommand{\arraystretch}{1.13}
\setlength{\tabcolsep}{3pt}
\begin{tabular*}{\linewidth}{@{\extracolsep{\fill}}lrrrrcrr@{}}
\toprule
\textbf{Metric} & \textbf{WO} & \textbf{WE} & \textbf{Mean $\Delta$} & \textbf{$d_z$} & \textbf{95\% CI} & \textbf{p-value} & \textbf{Holm p} \\
\midrule
EEG $\alpha$ power (dB) & $2.43$ & $3.20$ & $+0.77$ & $+0.37$ & $[-0.02, 1.57]$ & $0.055$ & $0.657$ \\
EEG $\beta$ power (dB) & $7.34$ & $7.65$ & $+0.31$ & $+0.16$ & $[-0.41, 1.03]$ & $0.383$ & $1.000$ \\
Heart rate (bpm) & $93.12$ & $91.93$ & $-1.19$ & $-0.19$ & $[-3.55, 1.17]$ & $0.311$ & $1.000$ \\
Resp. rate mean (breaths/min) & $18.67$ & $18.10$ & $-0.57$ & $-0.25$ & $[-1.43, 0.28]$ & $0.182$ & $1.000$ \\
Resp. rate SD (breaths/min) & $2.70$ & $2.81$ & $+0.11$ & $+0.11$ & $[-0.26, 0.47]$ & $0.550$ & $1.000$ \\
\addlinespace[3pt]
Mental demand & $21.55$ & $23.79$ & $+2.24$ & $+0.35$ & $[-0.23, 4.71]$ & $0.073$ & $0.808$ \\
Physical demand & $54.83$ & $51.21$ & $-3.62$ & $-0.26$ & $[-8.85, 1.61]$ & $0.167$ & $1.000$ \\
Temporal demand & $23.62$ & $25.52$ & $+1.90$ & $+0.27$ & $[-0.76, 4.56]$ & $0.155$ & $1.000$ \\
Performance & $50.86$ & $52.93$ & $+2.07$ & $+0.20$ & $[-1.82, 5.96]$ & $0.285$ & $1.000$ \\
Effort & $41.55$ & $44.48$ & $+2.93$ & $+0.27$ & $[-1.18, 7.05]$ & $0.156$ & $1.000$ \\
Frustration & $13.45$ & $14.31$ & $+0.86$ & $+0.10$ & $[-2.59, 4.31]$ & $0.613$ & $1.000$ \\
\addlinespace[3pt]
Weighted NASA-TLX & $42.74$ & $42.16$ & $-0.57$ & $-0.07$ & $[-3.86, 2.71]$ & $0.723$ & $1.000$ \\
\bottomrule
\end{tabular*}
\par\smallskip\begin{minipage}{\linewidth}\footnotesize
\emph{Note:} Values show condition means, paired mean differences (WE minus WO), 95\% CIs, standardized effect sizes (Cohen's $d_z$), uncorrected two-sided p-values, and Holm-adjusted p-values across 12 tests (none significant). Differences were computed from unrounded data; higher performance scores indicate worse self-rated performance.
\end{minipage}
\end{table*}

\subsection{Model screening and modality ablation}\label{sec:3.2}

In WO LOSO validation, the training-fold weighted NASA-TLX median split T ranged from 45.50 to 46.00, partitioning WO sessions into 14 relatively high-workload and 15 relatively low-workload cases.
On directly concatenated 5D features, the five standard classifiers achieved LOSO BAs of 72.14\% for LR (AUC 0.8333), 75.71\% for SVM (0.8524), 76.19\% for KNN (0.8619), 79.29\% for RF (0.8619), and 82.86\% for XGBoost (0.8476).
R-DKRC achieved the best WO performance, correctly classifying 27/29 participants (14/14 high, 13/15 low) with ACC = 93.10\%, BA = 93.33\% (95\% CI: 83.33\%--100.00\%), and AUC = 0.9667 (95\% CI: 0.8942--1.0000; Table~\ref{tab:3} and Fig.~\ref{fig:6}).

Modality ablation showed that session respiration alone provided the strongest single-modality discrimination (25/29 correct; BA 86.43\%, AUC 0.9238), substantially outperforming EEG alone (75.71\%), HR alone (58.33\%), and EEG + HR (79.29\%).
Adding EEG to respiration increased AUC to 0.9524 (BA unchanged at 86.43\%), whereas adding HR raised BA to 90.00\%.
Trimodal R-DKRC correctly classified two more participants than respiration alone, increasing BA by 6.90 percentage points (stratified paired bootstrap 95\% CI: 0.00 to 17.38 percentage points; McNemar $p=0.50$).
Among fusion comparators, 5D concatenation + KNN (76.19\%), stacking (86.43\%), and coverage-adaptive weighting (86.67\%) trailed R-DKRC, whereas 1:1:2 fixed-weight fusion (BA 93.33\%, AUC 0.9619) yielded identical binary classifications to R-DKRC on every participant.

\subsection{Cross-condition classification and individual variability}\label{sec:3.3}

Applying each fold's frozen WO model parameters and split T directly to the held-out WE session partitioned WE sessions into 19 relatively high-workload and 10 relatively low-workload cases.
R-DKRC correctly classified all 19 high-workload and 8/10 low-workload participants (Table~\ref{tab:3}), maintaining ACC = 93.10\% (27/29) with BA = 90.00\% (95\% CI: 75.00\%--100.00\%) and AUC = 0.9079 (95\% CI: 0.6917--1.0000).
Relative to WO testing, cross-condition BA decreased by 3.33 percentage points (95\% CI: $-$16.07 to +7.95 percentage points) and AUC by 0.0588, with a wide CI spanning zero.
Fixed 1:1:2 weighting again yielded identical binary classifications to R-DKRC for all 29 participants in both conditions.

\begin{table*}[p]
\centering
\caption{LOSO classification and fusion results under both conditions}
\label{tab:3}
\small
\renewcommand{\arraystretch}{1.13}
\setlength{\tabcolsep}{3pt}
\begin{tabular*}{\linewidth}{@{\extracolsep{\fill}}lrrrrrrr@{}}
\toprule
\textbf{Model} & \textbf{WO BA (\%)} & \textbf{WO AUC} & \textbf{WE ACC (\%)} & \textbf{WE BA (\%)} & \textbf{WE SEN (\%)} & \textbf{WE SPE (\%)} & \textbf{WE AUC} \\
\midrule
RESP & 86.43 & 0.9238 & 89.66 & 89.74 & 89.47 & 90.00 & 0.8974 \\
EEG + RESP & 86.43 & 0.9524 & 89.66 & 87.37 & 94.74 & 80.00 & 0.9053 \\
ECG + RESP & 90.00 & 0.9476 & 86.21 & 84.74 & 89.47 & 80.00 & 0.8947 \\
\addlinespace[3pt]
5D Concat. + KNN & 76.19 & 0.8619 & 75.86 & 69.74 & 89.47 & 50.00 & 0.8816 \\
Fixed 1:1:2 & 93.33 & 0.9619 & 93.10 & 90.00 & 100.00 & 80.00 & 0.9053 \\
Stacking & 86.43 & 0.9238 & 86.21 & 84.74 & 89.47 & 80.00 & 0.8632 \\
\addlinespace[3pt]
\textbf{R-DKRC} & \textbf{93.33} & \textbf{0.9667} & \textbf{93.10} & \textbf{90.00} & \textbf{100.00} & \textbf{80.00} & \textbf{0.9079} \\
\bottomrule
\end{tabular*}
\par\smallskip\begin{minipage}{\linewidth}\footnotesize
\emph{Note:} All models were trained exclusively on the remaining 28 participants' WO sessions per fold with frozen parameters and subjective split T. RESP, EEG, and ECG (heart rate) correspond to R, E, and H in the text and figures.
\end{minipage}
\end{table*}

In WE testing, R-DKRC missed two fewer high-workload cases but incurred one additional false positive compared with respiration alone (26/29 correct, BA 89.74\%), raising ACC by 3.45 percentage points but BA by only 0.26 percentage points (McNemar $p=1.00$).
Post-hoc inspection revealed that all three altered predictions lay at the 3/7 respiration neighbor-vote boundary (base score 0.4286), which contained 2 high-workload and 3 low-workload WE cases: dual-kernel correction elevated the two high-workload scores to 0.5988 and 0.5212 (both exceeding 0.5) while adjusting the three low-workload scores to 0.2330, 0.5042, and 0.4317 (one crossing 0.5).
Simply relaxing the respiration-only threshold from 4/7 to 3/7 votes eliminated both misses as well, but increased false positives to 4 and reduced BA to 80.00\%.

\begin{figure*}[p]
  \centering
  \includegraphics[width=\linewidth,height=.635\textheight,keepaspectratio]{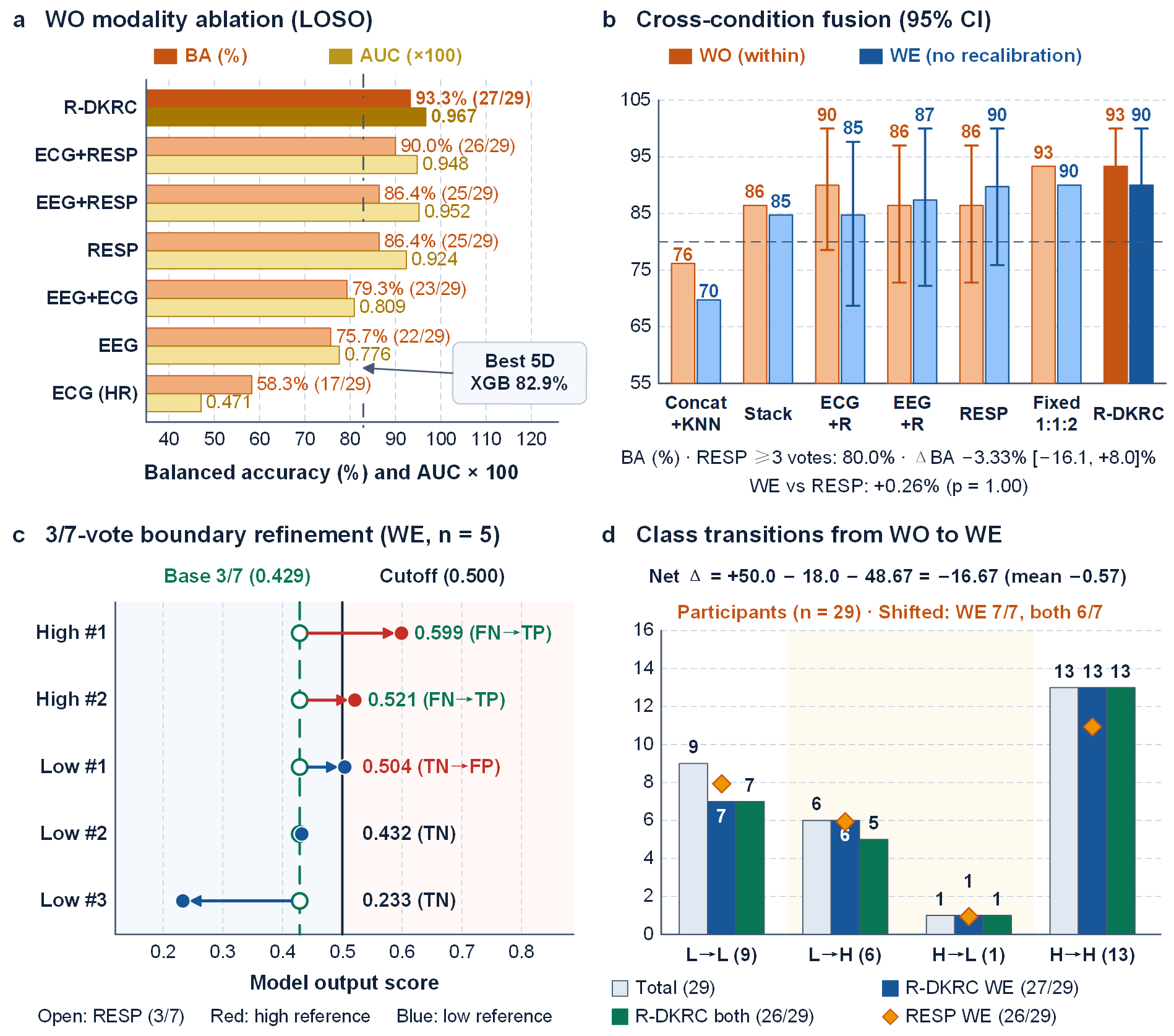}
  \caption{Workload classification in 29 participants. Panels show unassisted (WO) modality ablation (a), balanced accuracy (BA) with 95\% confidence intervals where shown (b), assisted (WE) cases with three positive respiratory votes out of seven (c), and low (L) and high (H) workload transitions (d). AUC, area under the receiver operating characteristic curve. RESP, respiration. TP, TN, FP and FN denote true positives, true negatives, false positives and false negatives.}
  \label{fig:6}
\end{figure*}

Across both sessions, R-DKRC correctly classified 26/29 participants in both WO and WE.
Seven participants changed reference workload class between conditions (6 low-to-high, 1 high-to-low); R-DKRC correctly classified all 7 in WE and 6/7 in both sessions.
Score decomposition explained how a slight group-mean decrease coexisted with more high-workload cases: the 6 low-to-high participants gained +50.00 points in total, the 1 high-to-low participant decreased by $-$18.00 points, and the remaining 22 non-crossing participants decreased by $-$48.67 points in total, yielding a net cohort change of $-$16.67 points (mean $-$0.57) alongside a net increase of 5 high-workload cases (from 14 to 19; Fig.~\ref{fig:6}).

\subsection{Smart-glasses display demonstration}\label{sec:3.4}

\begin{figure*}[p]
  \centering
  \includegraphics[width=\linewidth,height=.897\textheight,keepaspectratio]{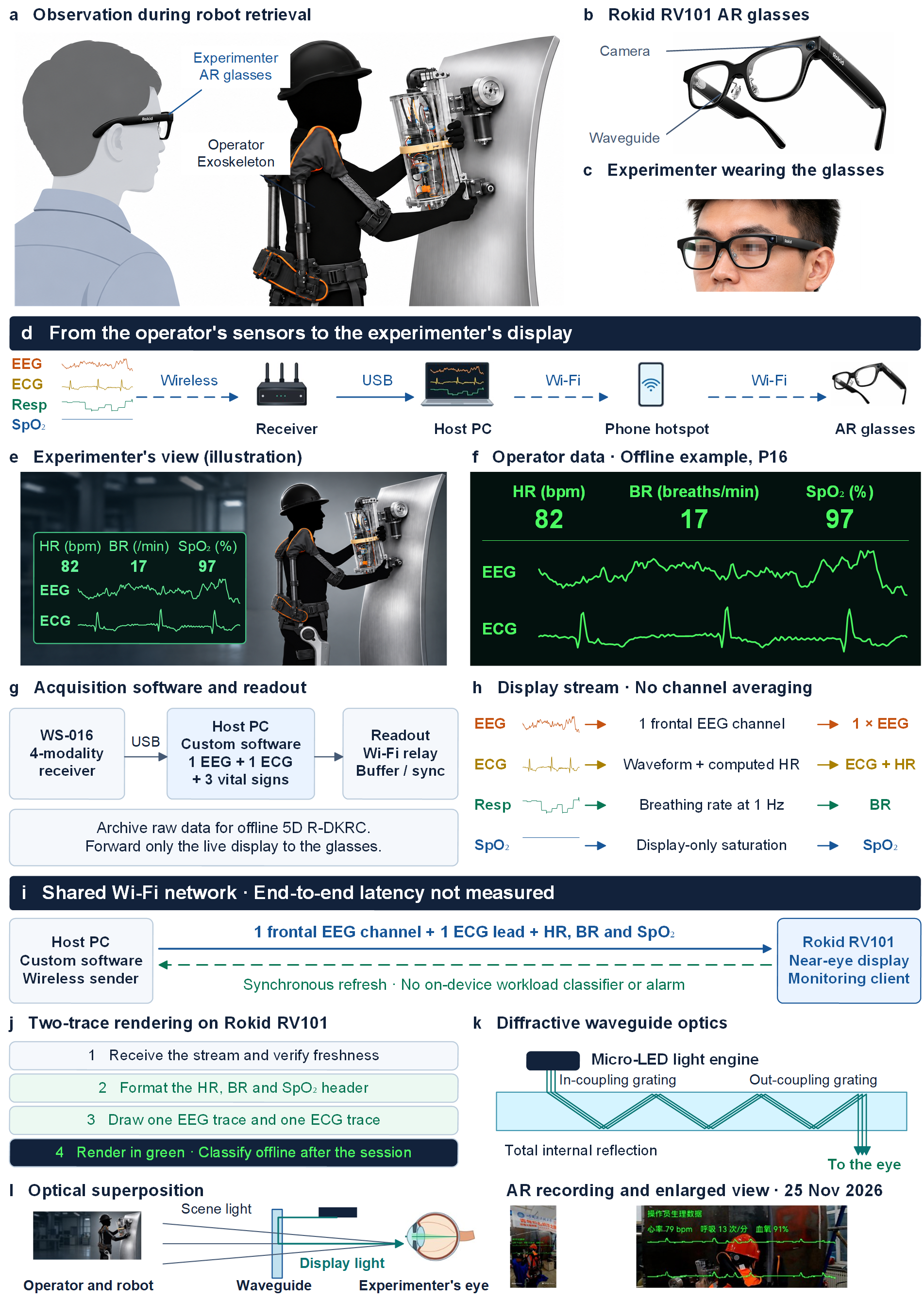}
  \caption{Wireless physiological display during robot retrieval. Panels a--d show the observer, equipment and transmission path. Panels e, f and l show the displayed single-channel EEG and ECG waveforms alongside HR, BR and $\mathrm{SpO}_2$. Panels g--k describe custom host-PC acquisition, streaming, two-trace rendering and optics. HR, heart rate. BR, breathing rate. $\mathrm{SpO}_2$, peripheral oxygen saturation. Workload classification was performed offline.}
  \label{fig:7}
\end{figure*}

During on-site demonstration, an observer wearing Rokid RV101 smart glasses monitored the operator performing robot retrieval while the near-eye interface updated wirelessly from the host PC (Fig.~\ref{fig:7}).
The upper bar displayed heart rate, respiratory rate (breathing rate, BR), and $\mathrm{SpO}_2$ values, displaying one frontal EEG waveform and one ECG waveform (Fig.~\ref{fig:7}e, f, l) without obstructing the observer's field of view.
Notably, this prototype demonstrated wireless physiological visualization only; no online workload classifier or alarm was deployed on the glasses (all classification was offline post-session), and end-to-end display latency and continuous-operation reliability remain to be quantitatively measured.

\section{Discussion}\label{sec:4}

This study evaluated whether a multimodal physiological workload model calibrated on conventional manual handling can be applied without recalibration after introducing upper- and lower-limb exoskeletons during magnetic wall-climbing robot retrieval.
Three main findings emerged: with WO parameters frozen, R-DKRC correctly classified 27/29 participants in each condition (26/29 in both conditions) and tracked 6/7 class-switching individuals; session respiration provided the strongest single-modality discrimination, with pre-action EEG and HR offering marginal boundary refinement; and no paired physiological or subjective differences reached significance after correction, reflecting bidirectional individual responses to exoskeleton wear.

Regarding cross-condition distribution shifts induced by task changes or exoskeletons~\cite{ref28,ref29,ref30,ref31}, both WO and WE testing produced exactly two false positives among low-workload participants; because the low-workload denominator shrank from 15 in WO to 10 in WE, specificity dropped from 86.67\% to 80.00\%, explaining why overall accuracy stayed unchanged while BA declined by 3.33 percentage points.
Given the wide 95\% CI ($-$16.07 to +7.95 percentage points), performance equivalence between conditions cannot be claimed.
Moreover, uncalibrated model scores cannot be directly mapped to NASA-TLX point values or instantaneous peak exertion.

The dominance of session respiration reflects the predominantly physical nature of robot retrieval (physical demand 54.83 and 51.21 vs. mental demand 21.55 and 23.79): respiratory rate and variability respond jointly to metabolic load and task stress~\cite{ref19,ref20,ref35} while spanning the full task cycle, whereas pre-action 10 s EEG and HR windows were chosen to evade heavy motion artifacts~\cite{ref21,ref22} and therefore omitted active exertion while remaining susceptible to preparatory attention~\cite{ref18}.
Multimodal fusion is sensitive to feature redundancy and weighting~\cite{ref50,ref51}: direct 5D concatenation degraded nearest-neighbor distances, whereas R-DKRC preserved respiration geometry, and in WE testing all three changes in binary classification occurred at the 3/7 respiratory voting boundary, outperforming naive threshold relaxation.
Still, because WE BA improved by only 0.26 percentage points over respiration alone ($p=1.00$) and yielded identical binary classifications to 1:1:2 fixed weighting, current data do not establish clear superiority of dual-kernel fusion over simpler alternatives.

Exoskeleton effects depend strongly on device architecture and task context~\cite{ref04,ref05,ref06,ref08,ref09,ref10,ref11,ref12}.
Here, slight mean reductions in physical demand alongside modest increases in mental demand and effort echoed prior observations of inter-subject divergence and opposing subscale shifts~\cite{ref07,ref15,ref16}, though none survived Holm correction.
Three distinct questions must not be conflated: between-subject relative workload classification, within-subject class shifts, and group-mean unloading.
The rise in high-workload cases from 14 to 19 depended solely on threshold crossings around the training median, whereas the $-$0.57 mean shift reflected cohort-wide net change; thus, classification outputs neither prove overall exoskeleton unloading nor constitute ergonomic safety limits.

From a measurement and industrial deployment perspective, three practical implications follow.
First, exoskeleton evaluations should examine physical and cognitive subscales alongside individual variability rather than relying on group averages alone~\cite{ref13,ref15}.
Second, physiological monitoring for high-dynamic physical handling should prioritize motion-tolerant respiratory sensing before weighing the miss-versus-false-alarm cost of adding frontal EEG and ECG.
Third, shipyards with existing unassisted workload models may initially reuse them for post-session offline screening after introducing exoskeletons, provided target-workstation reference thresholds are verified and hardware-triggered synchronization is added to eliminate inter-device clock uncertainty~\cite{ref24}.

Several limitations warrant note.
Paired quality control reduced the cohort from 44 to 29 young males and shifted sequence balance to 12 vs. 17, leaving potential selection bias and residual carryover; concurrent wear precluded isolating upper- versus lower-limb exoskeleton effects; and lacking a hardware trigger prevented absolute synchronization verification.
Furthermore, preprocessing, model selection, and evaluation occurred within one cohort (with post-inspection questionnaire verification), introducing potential selection bias and small-sample variance~\cite{ref52,ref53}.
Although Rokid RV101 demonstrated wireless near-eye display, current classification remains offline and session-level; external multi-site validation, latency quantification, and continuous online workload estimation remain future work.

\section{Conclusions}\label{sec:5}

To determine whether physiological workload models calibrated on conventional manual handling require recalibration after exoskeleton introduction, we evaluated recalibration-free cross-condition applicability in 29 participants (58 sessions, 174 retrievals) performing magnetic wall-climbing robot retrieval.
With unassisted training parameters and median splits frozen, R-DKRC correctly classified 27/29 participants per condition (ACC = 93.10\%) and 26/29 in both conditions (89.66\%), with BA = 93.33\% and 90.00\%, AUC = 0.9667 and 0.9079; 19/19 WE high-workload cases detected.
In WE testing, trimodal fusion reduced misses by two at the cost of one false positive (+0.26 percentage points BA, $p=1.00$) and yielded identical binary classifications to fixed-weight fusion, while no paired physiological or subjective differences were significant.
By combining motion-avoiding pre-action windows with full-session respiration in a respiration-guided residual correction framework---paired with a Rokid RV101 wireless display prototype---this work quantifies modality gains and recalibration-free feasibility under strict subject-independent validation.
Future work should incorporate hardware-synchronized sensing in larger external cohorts to assess cross-workstation generalization and enable continuous online workload estimation.

\section*{Funding}
This work was supported by the National Key Research and Development Program of China [grant number 2023YFB4704604]. The funder had no role in the study design, data collection, analysis or interpretation, preparation of the manuscript, or decision to submit it for publication.

\section*{CRediT authorship contribution statement}
\textbf{Chengwen Zhang:} Software, Formal analysis, Writing -- original draft, Data curation (data processing). \textbf{Dongyu Xie:} Data curation, Visualization. \textbf{Hongpeng Yu:} Methodology (joint evaluation of physical and mental workload). \textbf{Yan Xu:} Project administration (coordination of experimental sessions). \textbf{Cong Zhang:} Project administration (coordination of experimental sessions). \textbf{Song Tong:} Methodology (subjective workload assessment and crossover study design). \textbf{Haihang Wang:} Conceptualization (experimental approach). \textbf{He Xu:} Methodology (integrated assessment of physical and mental workload), Supervision, Funding acquisition.

% Adjust this after substantive changes to the paper's pagination.
\IEEEtriggeratref{50}
\bibliographystyle{IEEEtran}
\bibliography{ref}
\end{document}